\documentclass[pdflatex,sn-mathphys-num]{sn-jnl}
\ifdefined\pdfminorversion\pdfminorversion=7\relax\fi
\usepackage{booktabs} 
\usepackage{amsmath,amssymb,amsfonts}
\usepackage{graphicx}  

\begin{document}

\title{AAR-WaveMamba: An Efficient and Lightweight Animal Activity Recognition Model Based on Wavelet Packet Decomposition and Mamba}

\author[1]{\fnm{Dongfang} \sur{Wang}}\email{241080014@hdu.edu.cn}
\author*[1,2,3]{\fnm{Axiu} \sur{Mao}}\email{axiu.mao@hdu.edu.cn}
\author[1]{\fnm{Lei} \sur{Shen}}\email{shenlei@hdu.edu.cn}
\author[1,2]{\fnm{Wenbin} \sur{Jiang}}\email{wbjiang@hdu.edu.cn}
\author[1,2]{\fnm{Shaowei} \sur{Jiang}}\email{jiangsw@hdu.edu.cn}
\author[3]{\fnm{Kaiying} \sur{Wang}}\email{zjuwky@zju.edu.cn}

\affil[1]{\orgdiv{School of Communication Engineering}, \orgname{Hangzhou Dianzi University}, \orgaddress{\city{Hangzhou}, \postcode{310018}, \country{China}}}
\affil[2]{\orgdiv{Zhejiang Provincial Key Laboratory of Low Altitude Ubiquitous Networking Technology}, \orgname{Hangzhou Dianzi University}, \orgaddress{\city{Hangzhou}, \postcode{310018}, \country{China}}}
\affil[3]{\orgdiv{College of Biosystems Engineering and Food Science}, \orgname{Zhejiang University}, \orgaddress{\street{866 Yuhangtang Road}, \city{Hangzhou}, \postcode{310058}, \country{China}}}

\abstract{Accurate animal activity recognition is essential for intelligent livestock management. However, existing methods frequently overlook the directional heterogeneity of multi-axis sensor data and struggle to effectively integrate multi-scale time-frequency information. To address these issues, we propose AAR-WaveMamba, a novel lightweight framework designed to synergize the efficient state space modeling of the Mamba blocks with multi-scale time-frequency analysis. Specifically, the framework first incorporates a Dimension-Aware Data Enhancement (DAE) module to process raw sensor signals. By dynamically recalibrating the importance of each axis, this module explicitly addresses directional heterogeneity, enhancing behavior-relevant dimensions while effectively suppressing noise. Subsequently, to extract comprehensive full-band representations, we design a core Multi-scale Feature Fusion Module (MFF). This module intrinsically integrates Wavelet Packet Decomposition (WPD) for multi-resolution frequency analysis, Mamba blocks, and an adaptive feature routing mechanism. Within this fusion module, the routing mechanism dynamically calibrates the importance of different frequency sub-bands, ensuring that discriminative patterns are prioritized while feature redundancy is effectively suppressed. Extensive experiments on a goat dataset demonstrate that AAR-WaveMamba outperforms several deep learning baselines, including Transformer and Bi-LSTM. Our model achieves an overall accuracy of 90.94\% and a macro recall of 84.92\% while maintaining high inference efficiency with a throughput of 2845 samples/s.}

\keywords{Channel Routing Mechanism; Wavelet Packet Decomposition; State space model; Animal behavior recognition; Wearable sensor}

\maketitle

\section{Introduction}
\label{sec:introduction}
The precise recognition of animal behavior is fundamental to the evaluation of animal welfare, health status, and production efficiency in modern livestock farming. Traditional behavior monitoring methods are mainly based on manual observation protocols, such as scanning or continuous recording, which are labor-intensive, time-consuming, and susceptible to subjective bias \cite{ruet2022horse,guarino2017blueprint}. These limitations severely restrict their scalability and applicability in large-scale or long-term monitoring scenarios. With the rapid development of wearable sensing technologies and deep learning methods, automated animal behavior recognition have become an important research direction \cite{rohan2024application,mao2023deep}.

\begin{figure}[htbp]
    \centering 
    \includegraphics[width=\columnwidth]{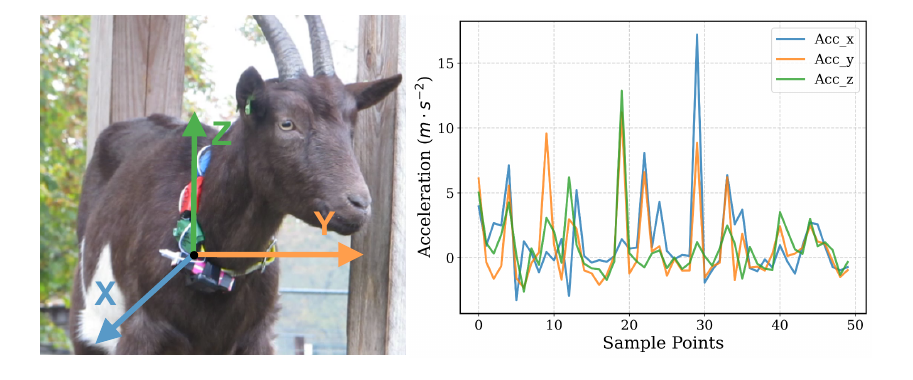}
    \caption{(a) Illustration of a goat equipped with a wearable sensor \cite{kamminga2018robust}. (b) A corresponding 2-second tri-axial acceleration data sample.}
    \label{fig:goat_coords}
\end{figure}

\begin{figure*}[htbp]
    \centering 
    \includegraphics[width=\textwidth]{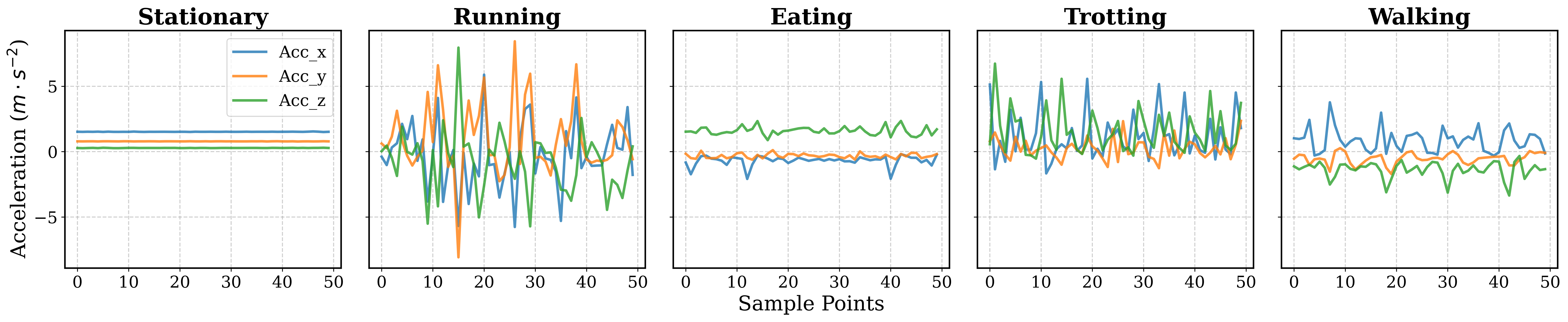}
    \caption{Comparison of tri-axial acceleration signatures for Stationary, Running, Eating, Trotting, and Walking behaviors.}
    \label{fig:waveforms}
\end{figure*}

Among various wearable sensor modalities, tri-axial accelerometers have become the most widely adopted choice due to their ability to continuously capture multi-dimensional motion information at low cost \cite{nogoy2022high,pavlovic2021classification,balasso2023uncovering}. Despite their extensive use, a critical property of accelerometer data is often overlooked, namely the directional heterogeneity of animal movements. As illustrated in Fig.~\ref{fig:goat_coords}, the sensor defines a specific spatial coordinate system relative to the body of the animal. Consequently, different behaviors exhibit strong direction-specific characteristics in the spatial domain. As visualized by the distinct signal waveforms in Fig.~\ref{fig:waveforms}, the movement patterns of various behaviors (e.g. walking versus Eating) present unique amplitude variations and dynamic characteristics across the X, Y and Z axes. To process these multi-axis signals, conventional approaches usually treat the three axes equally \cite{arcidiacono2017development}. This axis-agnostic strategy neglects the fact that different spatial directions unevenly contribute to characterizing specific behaviors, thereby limiting the robustness of the system. Therefore, introducing a mechanism that can dynamically adjust the importance of sensor channels before feature extraction is of great significance.

Beyond raw spatial signals, extracting robust representations from sensor data is equally critical. Traditional features in the time-domain and the frequency-domain, such as statistical moments or spectral entropy, have been widely used in animal behavior recognition \cite{mladenova2024evaluation}. However, these handcrafted features often fail to capture transient and non-stationary patterns inherent in animal motion signals. To accurately characterize these dynamic patterns, advanced time-frequency analysis is highly required. In this regard, Wavelet Packet Decomposition (WPD) serves as an effective solution by providing a full-band time-frequency representation, offering a finer spectral resolution than the conventional Discrete Wavelet Transform (DWT) \cite{jin2021effect}. By decomposing both low-frequency approximations and high-frequency details, the WPD preserves subtle textural characteristics associated with intense or short-duration movements. Nevertheless, WPD inherently generates multiple sub-band sequences. When coupled with the inherently long temporal duration of the raw sensor data, this proliferation of frequency bands significantly expands the feature space. Such complex and massive feature representations pose substantial computational challenges for subsequent modeling stages to efficiently capture long-range temporal dependencies.

To model such long sequential representations, the Transformer architecture has been gradually introduced into animal behavior recognition due to its ability to capture global temporal dependencies through self-attention mechanisms \cite{vaswani2017attention,zhao2025advancing,liu2024joint}. However, the rapidly increasing computational cost with sequence length makes Transformers inefficient when processing the expanded feature space produced by WPD. To alleviate this limitation, the Mamba model was recently proposed as a lightweight sequence modeling alternative based on selective state space modeling \cite{gu2024mamba}. By adopting an efficient information propagation mechanism, Mamba enables effective long-range temporal modeling with significantly reduced computational overhead. Recent studies have demonstrated the effectiveness of Mamba in biological and animal-related time-series analysis \cite{fazzari2025selective,fazzari2024mamba}. Despite these advances, existing approaches typically treat all time-frequency sub-bands equally. This band-agnostic strategy neglects the fact that different frequency components contribute unevenly to recognizing specific behaviors, thereby limiting the discriminative capacity of the model.

To address the aforementioned challenges—namely, the axis-agnostic spatial processing of multi-axis signals, the inefficient long-sequence modeling, and the band-agnostic treatment of expanded time-frequency spaces—this paper proposes a novel lightweight animal behavior recognition framework, termed AAR-WaveMamba. Specifically, the proposed framework first employs a Dimension-Aware Data Enhancement (DAE) module to dynamically evaluate and assign weights to different spatial axes. Subsequently, it integrates Wavelet Packet Decomposition (WPD) with the Mamba state space model and an adaptive routing mechanism to efficiently extract, model, and fuse discriminative full-band time-frequency representations. The main contributions of this work are summarized as follows:

\begin{itemize}
    \item We propose a novel lightweight framework named \textbf{AAR-WaveMamba}, designed to synergize the efficient state space modeling of the Mamba blocks with multi-scale time-frequency analysis for precise animal activity recognition.
    \item The framework incorporates a \textbf{Dimension-Aware Data Enhancement (DAE)} module to process raw sensor signals. By dynamically adjusting the importance of each axis, this module explicitly addresses the directional heterogeneity of tri-axial data, thereby enhancing behavior-relevant dimensions while effectively suppressing noise.
    \item We design a \textbf{Multi-scale Feature Fusion Module (MFF)} to extract comprehensive full-band time-frequency representations. Integrating an adaptive routing mechanism, this module dynamically calibrates the importance of different frequency sub-bands, ensuring that discriminative patterns are prioritized while redundancy is effectively suppressed.
    \item Extensive experiments performed on real-world goat datasets demonstrate that AAR-WaveMamba achieves superior recognition performance and inference efficiency compared to alternative state-of-the-art frameworks.
\end{itemize}

The remainder of this paper is structured as follows: \textbf{Section II} reviews related work. \textbf{Section III} provides a comprehensive description of the proposed architecture, including the DAE module and Multi-scale Feature Fusion design. \textbf{Section IV} details the datasets used and presents the experimental results. Finally, \textbf{Section V} discusses the research findings and discusses future work.

\section{Related Work}

\subsection{Deep Learning for Sensor-Based Animal Behavior Recognition}
Early animal behavior recognition systems predominantly relied on handcrafted time-domain and frequency-domain features combined with classical machine learning classifiers such as Support Vector Machines and Random Forests \cite{arcidiacono2017development,mladenova2024evaluation}. Although these approaches achieved reasonable performance for coarse-grained activity recognition, their limited representational capacity restricted their ability to model complex motion dynamics. With the advancement of deep learning, Convolutional Neural Networks (CNNs) have been widely adopted to automatically learn discriminative patterns from raw accelerometer signals. Nogoy \emph{et al.} \cite{nogoy2022high} employed a deep learning framework to classify cattle resting and feeding behaviors using neck-mounted tri-axial accelerometers, achieving an F1-score of up to 85\%. Pavlovic \emph{et al.} \cite{pavlovic2021classification} further demonstrated that CNNs outperform traditional classifiers in the recognition of cattle behavior, reporting an overall F1-score of 0.82 across three behavioral states. Similar CNN-based architectures have also been successfully applied to poultry \cite{pearce2024classification}, sheep \cite{yu2024recognition}, equine \cite{eerdekens2020automatic}, and canine behavior recognition tasks \cite{chambers2021deep}, indicating strong generalization between species.

To better capture temporal dependencies, Recurrent Neural Networks (RNNs), particularly Long Short-Term Memory (LSTM) networks, have been extensively explored. Wang \emph{et al.} \cite{wang2023classifying} applied RNNs to livestock accelerometry data and achieved an accuracy of 91.2\% for multi-class behavior recognition. Hybrid CNN–LSTM architectures have since become a dominant paradigm. Wu \emph{et al.} \cite{wu2021using} proposed a CNN-LSTM model to recognize the behavior of dairy cows in complex environments, reporting an impressive average accuracy of 97.6\%. Gao \emph{et al.} \cite{gao2023cnn} further introduced a CNN-BiLSTM network, improving robustness under environmental noise and achieving an overall accuracy of 94.3\% and a recall of 93.4\%.

Despite their effectiveness, the majority existing deep learning approaches process tri-axial accelerometer signals in an axis-agnostic manner, either by directly stacking multiple axes as input channels or by sharing convolutional kernels across all axes \cite{nogoy2022high,pavlovic2021classification,wu2021using}. This strategy implicitly assumes equal importance among the sensor axes and neglects the directional heterogeneity inherent in animal movements. Consequently, noise from non-dominant axes may propagate through the network, potentially degrading recognition performance. These limitations motivate the need for dimension-aware mechanisms that explicitly re-weight the contribution of each sensor axis.

\subsection{Time-Frequency Analysis in Animal Behavior Recognition}

Animal motion signals collected from wearable sensors are inherently non-stationary, containing both transient and periodic components. To address this challenge, time-frequency analysis methods have been widely employed. The Short-Time Fourier Transform (STFT) provides localized spectral representations but suffers from a fixed time–frequency resolution trade-off. Consequently, wavelet-based methods have been increasingly adopted to offer a more flexible multi-resolution analysis. Hosseininoorbin \emph{et al.} \cite{hosseininoorbin2021deep} constructed joint time–frequency representations using standard wavelet transforms for the recognition of cattle behavior, achieving an F1-score of 94.9\% for three behavior classes and outperforming time-domain-only approaches.

To further capture high-frequency details associated with abrupt movements, Wavelet Packet Decomposition (WPD) has been introduced into biological signal processing. By decomposing both the approximation and the detail coefficients, WPD enables a complete tiling of the time–frequency plane \cite{coifman1992entropy}. In the context of animal behavior classification, Jin and Wang \cite{jin2021effect} demonstrated that WPD-based processing significantly improves classification accuracy (from 86.4\% to 91.7\%) by preserving fine-grained textural characteristics of non-stationary signals.

Despite its superior spectral resolution, an $n$-level WPD inevitably generates $2^n$ sub-bands, leading to high-dimensional representations \cite{rhif2019wavelet}. To address the computational burden and potential performance degradation caused by such redundant frequency components, previous studies have explored various feature reduction techniques. Traditional approaches typically rely on manual sub-band selection or dimensionality reduction algorithms, such as Principal Component Analysis (PCA), before classification \cite{hosseininoorbin2021deep}. In recent deep learning paradigms, attention-based gating mechanisms have been proposed to adaptively select informative feature channels. However, these dynamic selection strategies have rarely been integrated directly at the WPD sub-band level for animal behavior recognition. This limitation indicates a significant need for adaptive feature routing mechanisms capable of automatically prioritizing behavior-relevant frequency components while suppressing redundant spectral information.

\subsection{Efficient Sequential Modeling: From Transformers to Mamba}

Modeling long-range temporal dependencies is critical for accurate animal behavior recognition. Transformer architectures, based on self-attention mechanisms, have demonstrated a strong capability to capture global temporal dependencies \cite{vaswani2017attention}. In animal behavior analysis, Taiwo \emph{et al.} \cite{taiwo2025vision} applied a Vision Transformer to pig group behavior recognition, achieving an accuracy of 82.8\%. Zhao \emph{et al.} \cite{zhao2025advancing} compared Transformer-based models with CNN–Transformer and LSTM–Transformer hybrids for calving time prediction, reporting superior long-term dependency modeling performance.

However, the computational and memory costs of self-attention grow rapidly with the sequence length, which limits the efficiency of Transformers when processing long-duration or high-dimensional time–frequency representations \cite{vaswani2017attention}. To address this limitation, recent research has explored structured State Space Models (SSMs) as efficient alternatives for sequence modeling. The Mamba architecture introduces selective state space modeling, enabling efficient information propagation with a lightweight design \cite{gu2024mamba}. Fazzari \emph{et al.} \cite{fazzari2024mamba} demonstrated that Mamba-based models outperform Transformer baselines on the Animal Kingdom dataset while reducing floating-point operations (FLOPs) by 48\% and model parameters by 38\%. Subsequent work further integrated Mamba with convolutional backbones for multi-scale modeling, confirming its suitability for biological and animal-related time-series analysis \cite{fazzari2025animal}.

Nevertheless, existing Mamba-based approaches typically process all input channels or time–frequency sub-bands uniformly. This band-agnostic strategy overlooks the uneven contribution of different frequency components to specific behaviors, which may dilute discriminative features. These limitations motivate the integration of adaptive feature routing mechanisms with efficient sequence models to fully exploit rich time–frequency representations.

\begin{figure}[htbp]
    \centering
    \includegraphics[width=\linewidth]{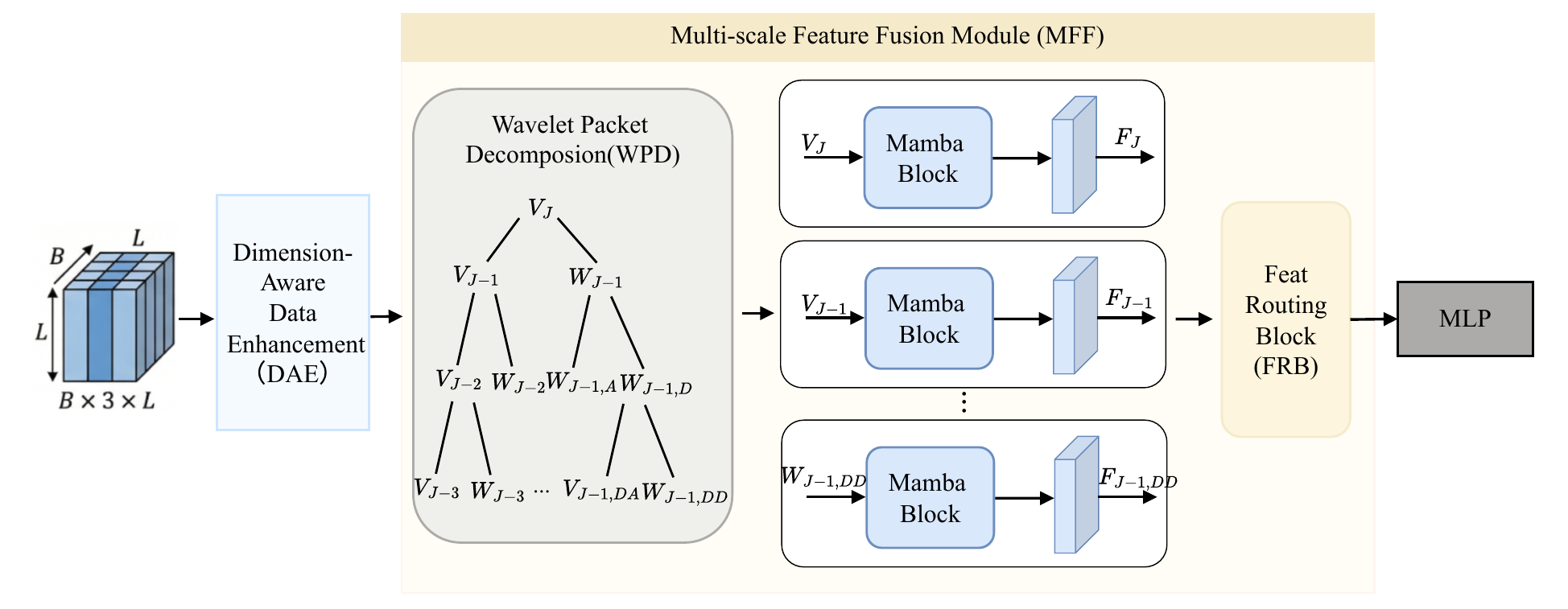}
    \caption{The overall architecture of the proposed multi-scale spectral--temporal model. The network mainly consists of three key components: a Dimension-Aware Data Enhancement (DAE) module, a Wavelet Packet Decomposition (WPD) module paired with parallel Mamba blocks, and a Multi-scale Feature Fusion Module (MFF). The raw 3-axis sensory input is first processed by the DAE to recalibrate spatial dimensions. The enhanced sequence is then decomposed into 15 sub-bands via WPD, which are subsequently fed into parallel Mamba blocks for temporal modeling. Finally, the MFF module dynamically routes and fuses these multi-scale features for the final classification task.}
    \label{fig:overview}
\end{figure}

\section{Research Method}

\subsection{Overall Architecture}

The overall architecture of the proposed model, illustrated in Fig.~\ref{fig:overview}, is designed to systematically extract, recalibrate, and fuse multi-scale spectral--temporal representations from multivariate time-series data. Given an input sensory sequence $X \in \mathbb{R}^{B \times 3 \times L}$, where $B$ denotes the batch size, $3$ represents the tri-axial sensor channels, and $L$ is the sequence length, the network initially processes the raw signal through a Dimension-Aware Data Enhancement (DAE) module. This module performs adaptive channel-wise recalibration to emphasize the most informative spatial dimensions and suppress sensor noise.

Following enhancement, the refined sequence $\hat{X}$ is subjected to a hierarchical time--frequency decomposition via a 3-level Wavelet Packet Decomposition (WPD) module. This yields a comprehensive set of $15$ distinct frequency sub-bands, capturing diverse spectral properties ranging from high-frequency transient patterns to low-frequency sustained behaviors. To model the complex temporal dynamics within each localized frequency band, we deploy parallel Mamba blocks, capitalizing on their linear-time sequence modeling capabilities. Finally, a Multi-scale Feature Fusion Module (MFF) dynamically evaluates the informational energy of each sub-band, applying adaptive routing weights to the parallel representations before a multi-layer perceptron (MLP) aggregates the optimal multi-scale features for final classification.

\subsection{Dimension-Aware Data Enhancement}

\begin{figure}[htbp]
    \centering
    \includegraphics[width=\linewidth]{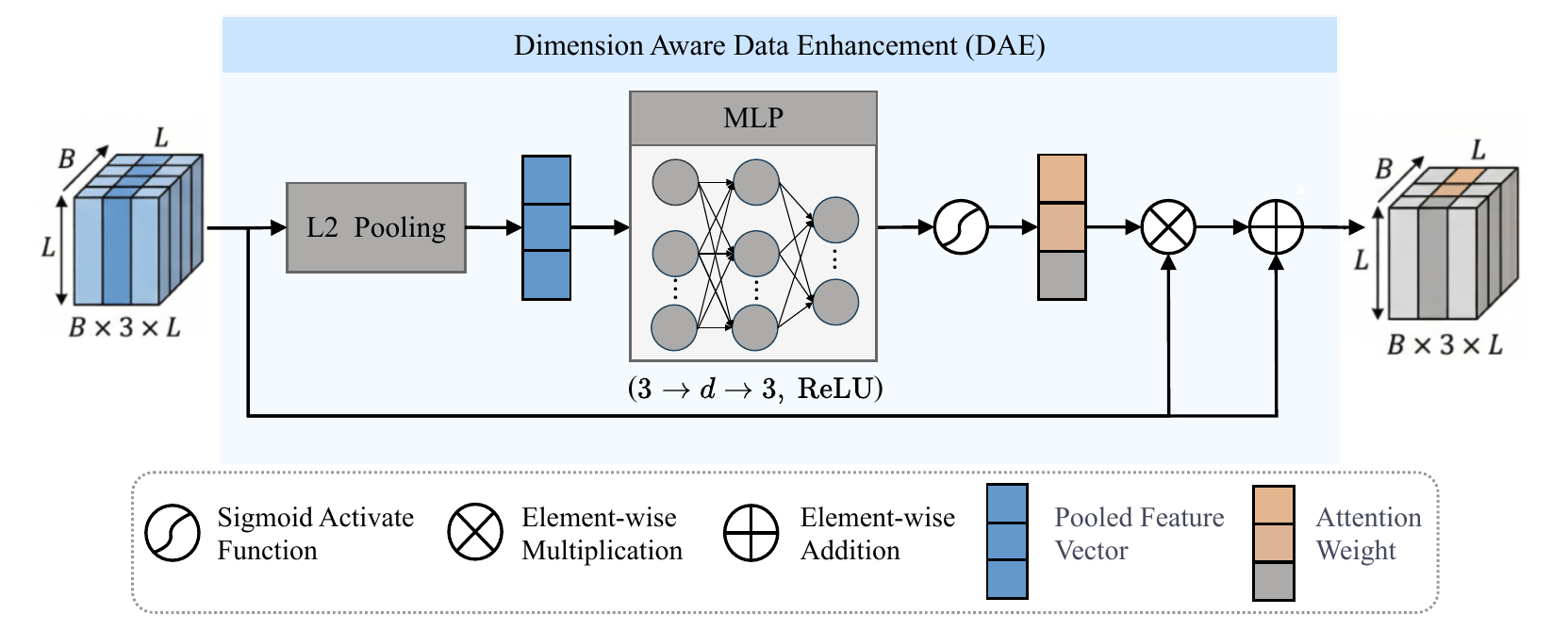}
    \caption{Detailed structure of the Dimension-Aware Data Enhancement (DAE) module. The input sequence $X$ undergoes $L_2$ pooling along the temporal dimension to extract an axis-specific pooled feature vector. This vector is passed through a bottleneck MLP and a Sigmoid activation function to generate direction-aware attention weights. The original input is then modulated via element-wise multiplication and stabilized with an element-wise addition to produce the enhanced representation.}
    \label{fig:dae}
\end{figure}

Sensory data frequently exhibits disproportionate energy distribution across different spatial axes depending on the target activity. To mitigate axis-wise noise and amplify salient directional features, we introduce the Dimension-Aware Data Enhancement (DAE) module, depicted in Fig.~\ref{fig:dae}.

The DAE module explicitly performs axis-wise energy modeling to achieve direction-aware recalibration. First, the input $X \in \mathbb{R}^{B \times 3 \times L}$ is compressed along the temporal dimension $L$ using an $L_2$ pooling operation. This extracts a robust, axis-specific energy descriptor $v \in \mathbb{R}^{B \times 3}$, which mitigates the impact of transient fluctuations while preserving the global energy profile of each sensor channel:
\begin{equation}
    v = \text{Pool}_{L_2}(X) = \sqrt{\frac{1}{L}\sum_{t=1}^{L} X_{:, :, t}^2}
\end{equation}
The energy descriptor $v$ is subsequently passed through an MLP with a bottleneck architecture defined by the transformation $(3 \rightarrow d \rightarrow 3)$. A ReLU activation function is applied within the hidden layer of dimension $d$ to capture non-linear cross-channel dependencies. The output is bounded by a Sigmoid activation function $\sigma(\cdot)$ to generate the direction-aware recalibration weights $\alpha_{\text{DAE}} \in \mathbb{R}^{B \times 3}$:
\begin{equation}
    \alpha_{\text{DAE}} = \sigma(\text{MLP}(v))
\end{equation}
Finally, these recalibration weights modulate the original input sequence via element-wise multiplication ($\odot$), followed by an element-wise residual addition ($\oplus$) to ensure gradient stability and prevent feature degradation during training:
\begin{equation}
    \hat{X} = (X \odot \alpha_{\text{DAE}}) \oplus X
\end{equation}
where $\hat{X} \in \mathbb{R}^{B \times 3 \times L}$ serves as the enhanced, dimension-aware input for the subsequent multi-scale decomposition phase.

\begin{figure}[htbp]
    \centering
    \includegraphics[width=\linewidth]{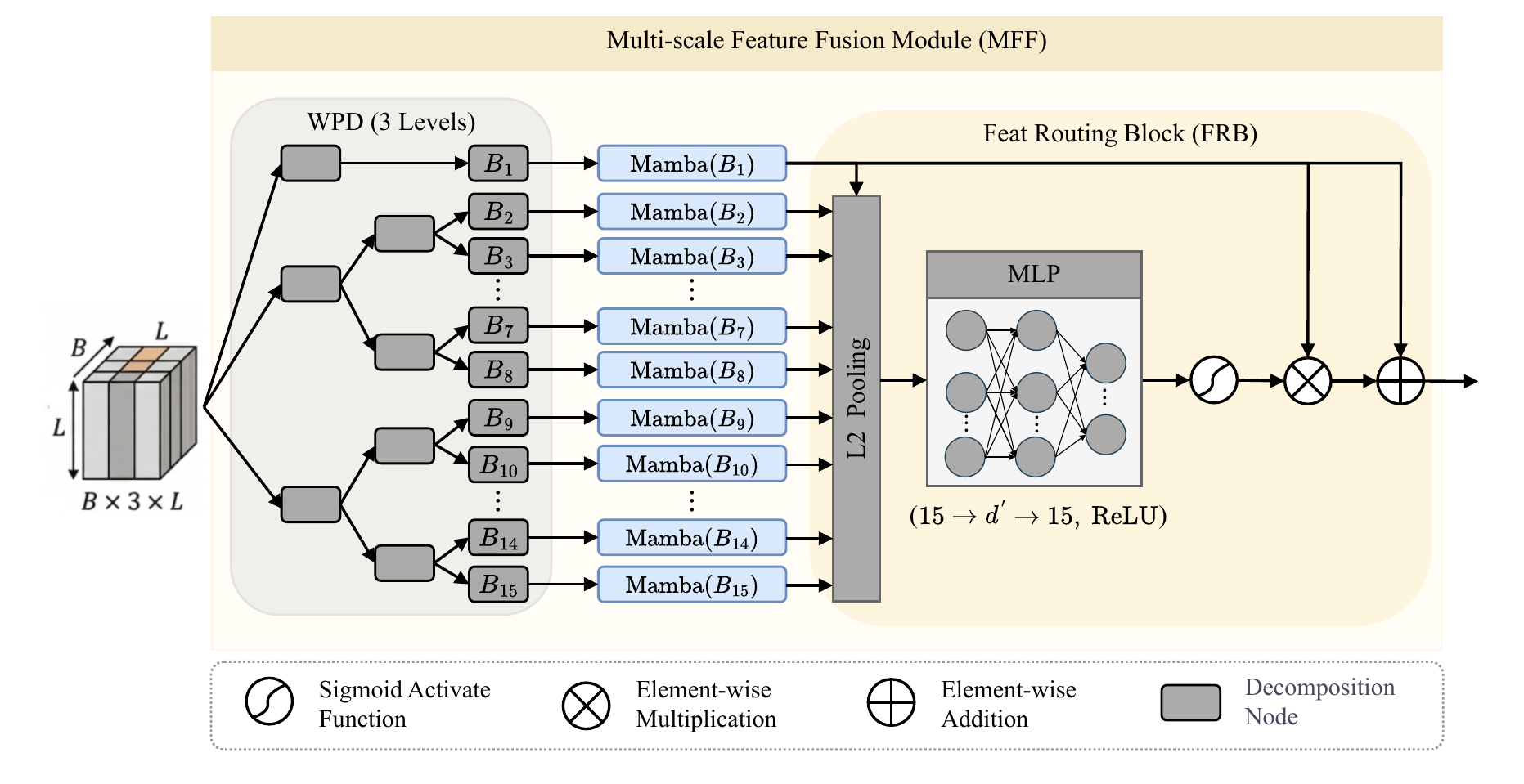}
    \caption{The architecture of the Multi-scale Feature Fusion Module (MFF). The enhanced data is decomposed into 15 sub-bands via a 3-level WPD. Each sub-band is processed independently by a Mamba block to capture temporal dynamics. To perform adaptive routing, the features are pooled to form an energy descriptor, which is processed by an MLP to compute routing weights. These weights dynamically recalibrate the parallel representations via element-wise multiplication and addition before final aggregation.}
    \label{fig:ffr}
\end{figure}

\subsection{Multi-scale Feature Fusion Module (MFF)}

To simultaneously capture multi-resolution temporal features, the enhanced signal $\hat{X}$ is decomposed using a 3-level Wavelet Packet Decomposition (WPD), as shown in Fig.~\ref{fig:ffr}. The WPD constructs a complete binary tree of wavelet coefficients, generating $15$ distinct frequency sub-bands, denoted as $\{B_1, B_2, \dots, B_{15}\}$.

Each sub-band sequence $B_i$ is independently processed by a dedicated Mamba block to extract continuous temporal dynamics without the quadratic complexity overhead typical of standard self-attention mechanisms. Let the extracted feature sequence for the $i$-th sub-band be $F^{(i)} \in \mathbb{R}^{B \times C \times L_i}$, where $L_i$ represents the sequence length of the specific sub-band and $C$ is the feature channel dimension.

Because not all frequency bands contribute equally to the final predictive task, we introduce the Feature Routing Block (FRB) to achieve adaptive routing. An $L_2$ pooling operation is applied across the temporal and channel dimensions of each $F^{(i)}$ to quantify the feature energy of each sub-band. These scalar values are concatenated to form a unified 15-dimensional energy descriptor vector $z \in \mathbb{R}^{B \times 15}$:
\begin{equation}
    z_i = \text{Pool}_{L_2}(F^{(i)}), \quad z = [z_1, z_2, \dots, z_{15}]
\end{equation}
To model the inter-band relationships and derive the optimal routing strategy, the energy descriptor $z$ is processed by a secondary MLP structured as $(15 \rightarrow d^{\prime} \rightarrow 15)$, equipped with a ReLU activation. A Sigmoid gating function is then applied to produce the adaptive routing weights $\alpha \in \mathbb{R}^{B \times 15}$:
\begin{equation}
    \alpha = \sigma(\text{MLP}(z))
\end{equation}
These routing weights dynamically recalibrate the multi-scale features. We apply element-wise multiplication ($\odot$) between each sub-band feature $F^{(i)}$ and its corresponding routing scalar $\alpha_i$, stabilized by a residual connection ($\oplus$):
\begin{equation}
    \hat{F}^{(i)} = (F^{(i)} \odot \alpha_i) \oplus F^{(i)}
\end{equation}
Through this multi-scale spectral--temporal modeling and adaptive recalibration, the network effectively suppresses redundant frequency components while highlighting salient semantic features. The routed features $\hat{F}^{(i)}$ are ultimately flattened and projected through a final MLP module to generate the output classifications.

\section{Experiments}
\subsection{Dataset Description}
In this study, we utilize the public Multi Sensor-Orientation Movement Data of Goats dataset collected by Kamminga et al. \cite{kamminga2018robust}. The data collection involved five distinct goats equipped with neck collars containing tri-axial accelerometers, gyroscopes, and magnetometers. Although the original sampling rate was 100 Hz, we downsampled the signals to 25 Hz to reduce computational redundancy while preserving essential motion characteristics. To generate input samples for the model, we employed a sliding window technique. The continuous data streams were segmented into fixed 2-second windows (resulting in a sequence length of $L=50$ time steps), with a 50\% overlap between consecutive windows to maintain behavioral continuity.

To construct a robust dataset for behavioral analysis, we performed specific preprocessing steps on the activity labels. Recognizing the kinematic similarities between foraging behaviors, we merged the ``Grazing'' and ``Eating'' classes into a unified class labeled as Eating. Consequently, our experiments focus on recognizing five distinct behaviors: Stationary, Running, Eating, Trotting, and Walking. Detailed descriptions of these activities are presented in Table \ref{tab:behaviors}.

\begin{table}[htbp]
\centering
\caption{Description of Behavioral Activities and Sample Distribution}
\label{tab:behaviors}
\renewcommand{\arraystretch}{1.2}
\begin{tabular}{@{}p{0.18\textwidth} p{0.56\textwidth} r@{}}
\toprule
\textbf{Activity} & \textbf{Description} & \textbf{Samples} \\
\midrule

Stationary & The animal lies on the ground or stands still, with occasional head movements or slow stepping. & 18531\\
Running & The animal gallops rapidly with high-intensity movement. & 373 \\
Eating & The animal pulls grass, eats hay, or consumes grains, involving characteristic head movements. & 15179 \\
Trotting & An intermediate phase between walking and running, characterized by a quick-paced gait. & 189 \\
Walking & The animal moves at a regular pace, ranging from very slow steps to near-trotting speeds. & 8671 \\
\hline
\end{tabular}
\end{table}

A critical challenge in animal behavior recognition is the variability in movement patterns across different individuals. To minimize the impact of individual differences and rigorously evaluate the model's generalization capability to unseen subjects, we adopted a Leave-One-Subject-Out Cross-Validation strategy. The dataset was divided into training (60\%, 3 goats), validation (20\%, 1 goat), and testing (20\%, 1 goat) sets based on individual identities. This setup ensures that the evaluation metrics reflect the model's robustness in real-world deployment scenarios.

\subsection{Implementation Details}
All experiments were implemented using the PyTorch framework and executed on a workstation equipped with a single NVIDIA GeForce RTX 5090 D GPU. To ensure reproducibility, the random seed was set to 10. The model architecture utilized the `coif2' wavelet basis with a decomposition level of 2. Key structural parameters were configured as follows: the state dimension ($d\_state$) was set to 4, and the convolution width ($d\_conv$) to 3.

During the training phase, the model was optimized using the standard Adam optimizer with an initial learning rate of $1 \times 10^{-3}$. We employed a global batch size of 512, and the training process was conducted for a maximum of 150 epochs. To effectively mitigate overfitting and ensure model robustness, we applied a dropout rate of 0.3 across the network layers and incorporated L2 regularization with a weight decay coefficient of 0.1. The generalization capability of the proposed method was evaluated using a subject-independent cross-validation strategy. 
\subsection{Evaluation Metrics}
To comprehensively evaluate the performance of the proposed method for animal behavior recognition, we employ four standard classification metrics: Accuracy, Precision, Recall, and F1-Score. Specifically, Accuracy measures the overall prediction correctness across all classes. Precision reflects the proportion of correctly predicted positive instances out of all positive predictions, while Recall (or Sensitivity) measures the model's ability to successfully identify all actual positive instances. The F1-Score provides a balanced assessment by calculating the harmonic mean of Precision and Recall, which is particularly valuable when handling imbalanced datasets. Given the multi-class nature of our dataset, we report the macro-averaged values for Precision, Recall, and F1-Score to ensure that performance on minority classes is equally weighted in the final evaluation. 

In addition to the classification metrics, we assess the computational efficiency of the models using three practical indicators. \textbf{Parameters} refer to the total number of learnable weights in the network, indicating the memory footprint. \textbf{FLOPs} (Floating Point Operations) measure the computational complexity and theoretical hardware workload during inference. Finally, \textbf{Throughput} represents the number of samples processed per second, reflecting the real-time processing capability of the model in actual deployment scenarios.

\section{Results and Discussion}
\label{sec:result}

\subsection{Comparative Analysis}
To comprehensively evaluate the performance of the proposed AAR-WaveMamba, we conducted a comparative study against several state-of-the-art baselines. As presented in Table \ref{tab:comparison}, AAR-WaveMamba achieves the highest accuracy, macro recall, and macro F1-score. Its macro precision is 81.52\%, compared with 81.56\% for the Transformer. Specifically, AAR-WaveMamba achieves an accuracy of \textbf{90.94\%} and a macro recall of \textbf{84.92\%}. The superior performance of our approach can be attributed to the selective state-space model's ability to efficiently capture long-range temporal dependencies. Unlike the Transformer baseline, which suffers from quadratic computational complexity, our model improves accuracy by 0.96 percentage points and macro recall by 5.16 percentage points while reducing FLOPs by approximately \textbf{94\%} (achieving a throughput of \textbf{2845 samples/s}). This significant boost in recall is particularly critical in precision livestock farming, as minimizing missed behavioral detections ensures timely intervention for potential animal health anomalies.

\begin{table*}[htbp]
\caption{Comparison with State-of-the-Art Models on Performance and Efficiency}
\label{tab:comparison}
\footnotesize
\setlength{\tabcolsep}{1.7pt}
\begin{tabular*}{\textwidth}{@{\extracolsep\fill}lccccccc} 
\toprule
\textbf{Model} & \textbf{Acc. (\%)} & \textbf{Prec. (\%)} & \textbf{Recall (\%)} & \textbf{F1 (\%)} & \textbf{Params (M)} & \textbf{FLOPs (G)} & \begin{tabular}{@{}c@{}}\textbf{Throughput} \\ \textbf{(samples/s)}\end{tabular} \\
\midrule
Bi-LSTM \cite{hochreiter1997long}     & 86.12 & 79.50 & 75.80 & 77.60 & 0.65 & 0.35 & 580 \\
ResNet-18 \cite{he2016deep}   & 88.45 & 80.25 & 78.10 & 79.16 & 0.85 & 0.42 & 1950 \\
Transformer \cite{vaswani2017attention} & 89.98 & \textbf{81.56} & 79.76 & 80.28 & 1.02 & 0.86 & 940 \\ 
\midrule
\textbf{Ours} & \textbf{90.94} & 81.52 & \textbf{84.92} & \textbf{83.07} & \textbf{0.32} & \textbf{0.05} & \textbf{2845} \\ 
\botrule
\end{tabular*}
\end{table*}

\subsection{Ablation Studies}
\subsubsection{Effectiveness of the Proposed Modules}
To verify the individual contributions of each core component, we conducted comprehensive ablation studies. The evaluated configurations included removing the Wavelet Packet Decomposition (\textit{w/o WPD}), the Dimension-Aware Data Enhancement module (\textit{w/o DAE}), and the Feature Routing Block (\textit{w/o FRB}). The quantitative results presented in Table \ref{tab:ablation} demonstrate that omitting the WPD results in the most significant performance degradation (4.79 percentage points). This confirms that raw time-domain analysis is insufficient for capturing the non-stationary characteristics of acceleration signals, and that WPD effectively disentangles complex kinetic signatures into distinct, informative frequency bands. Furthermore, removing the DAE module and the FRB leads to accuracy drops of 2.47 and 1.12 percentage points, respectively. These ablations clearly indicate that dynamically recalibrating spatial sensor axes and adaptively filtering out redundant frequency bands are crucial, allowing the network to focus its representational capacity on the most discriminative multi-scale features.

\begin{table}[htbp]
\caption{Ablation Study of Different Modules}
\label{tab:ablation}
\centering
\begin{tabular}{cccc}
\toprule
\textbf{WPD} & \textbf{DAE} & \textbf{FRB} & \textbf{Accuracy (\%)} \\ 
\midrule
$\times$     & $\checkmark$ & $\checkmark$ & 86.15 \\
$\checkmark$ & $\times$     & $\checkmark$ & 88.47 \\
$\checkmark$ & $\checkmark$ & $\times$     & 89.82 \\
$\checkmark$ & $\checkmark$ & $\checkmark$ & \textbf{90.94} \\ 
\botrule
\end{tabular}
\end{table}

\subsubsection{Feature Visualization}
\begin{figure}[htbp]
\centering
\includegraphics[width=\textwidth]{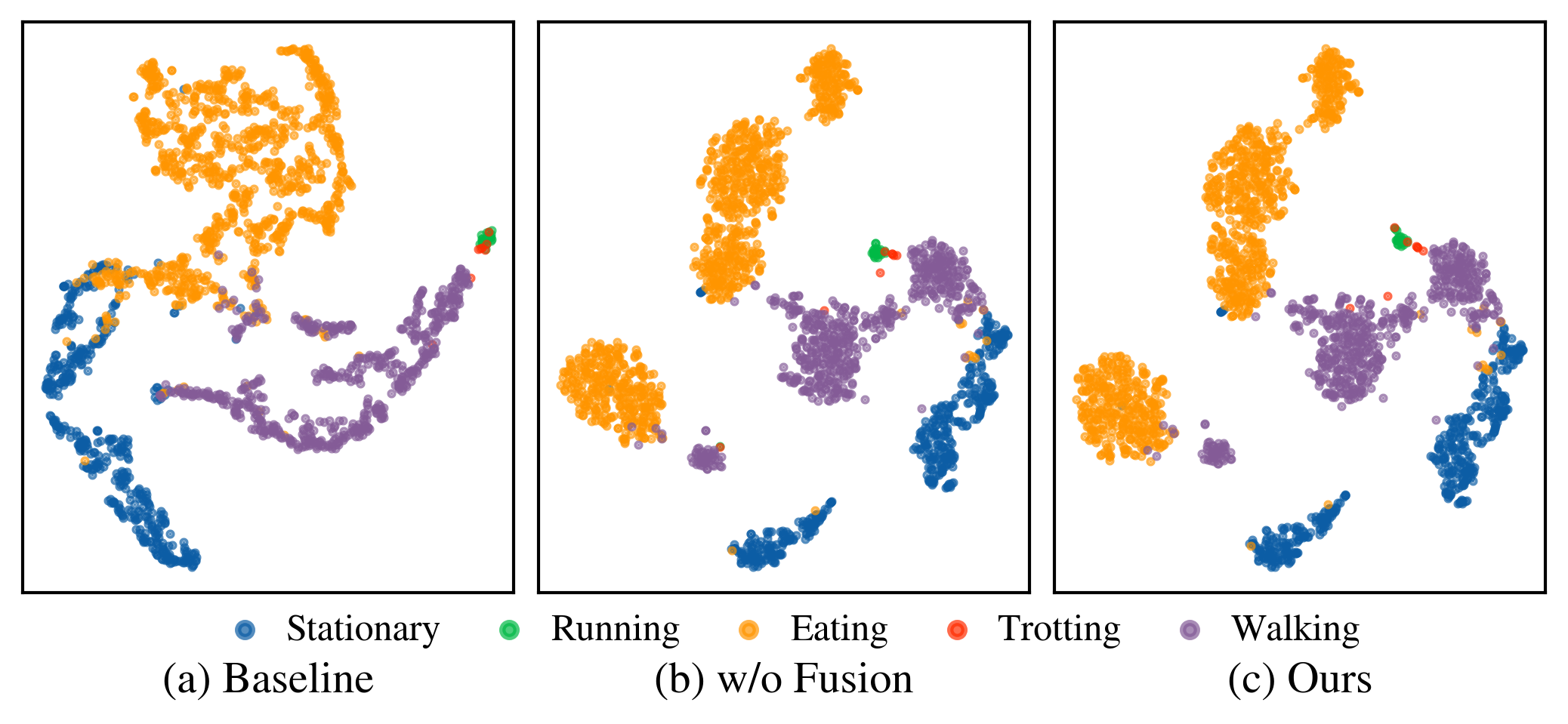}
\caption{t-SNE visualization of latent feature representations under different configurations: (a) Baseline (Standard Mamba), (b) WPD without Fusion Strategy, and (c) Proposed Adaptive Fusion (Ours).}
\label{fig:module_tsne}
\end{figure}

To intuitively understand how the proposed modules improve feature separability, we visualized the latent feature distributions using t-SNE. As shown in Figure \ref{fig:module_tsne}, the Baseline (OnlyMamba) exhibits scattered clusters with significant overlap, reflecting the difficulty of separating physically similar behaviors using raw sequence modeling. Incorporating WPD leads to the formation of preliminary clusters, yet redundancy persists. The final AAR-WaveMamba yields compact, well-separated clusters, visually demonstrating that our adaptive fusion strategy effectively maps highly entangled behavioral data into a highly discriminative latent space.

\subsubsection{Impact of Decomposition Strategy}
\begin{figure}[htbp]
\centering
\includegraphics[width=\textwidth]{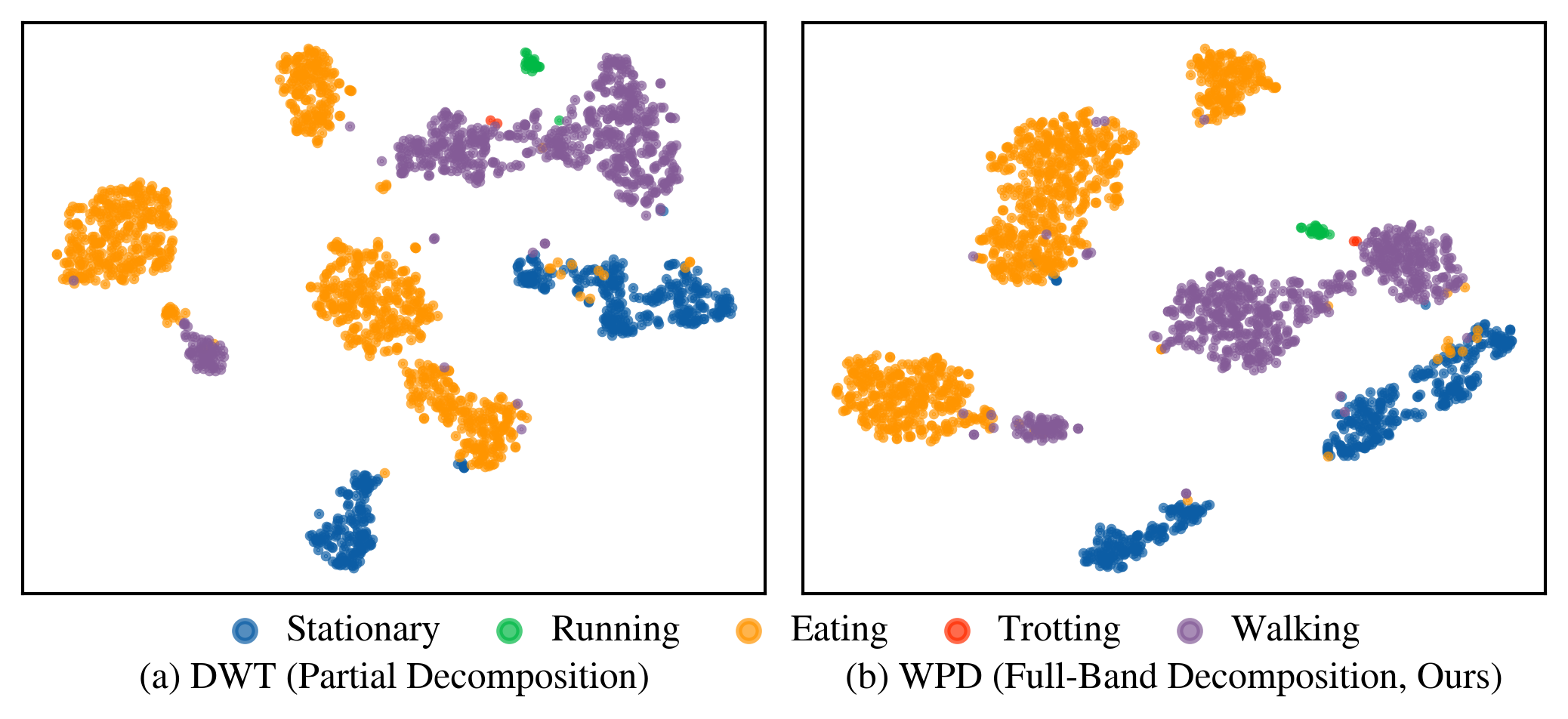} 
\caption{Comparison of feature representations learned using different decomposition strategies.}
\label{fig:dwt_wpd}
\end{figure}

We further evaluated the efficacy of WPD compared to the standard Discrete Wavelet Transform (DWT). As shown in Figure \ref{fig:dwt_wpd}, the DWT-based features exhibit indistinct decision boundaries because DWT only decomposes the low-frequency approximations, losing high-frequency transient details. In contrast, our WPD-based approach captures full-band information, resulting in enhanced intra-class compactness and inter-class separability. This is especially vital for distinguishing kinematically similar behaviors, such as Running and Trotting, which share baseline frequencies but differ in higher-frequency harmonic details.

\subsection{Visualization Analysis}
\subsubsection{Confusion Matrix Analysis}
\begin{figure}[htbp]
\centering
\includegraphics[width=\columnwidth]{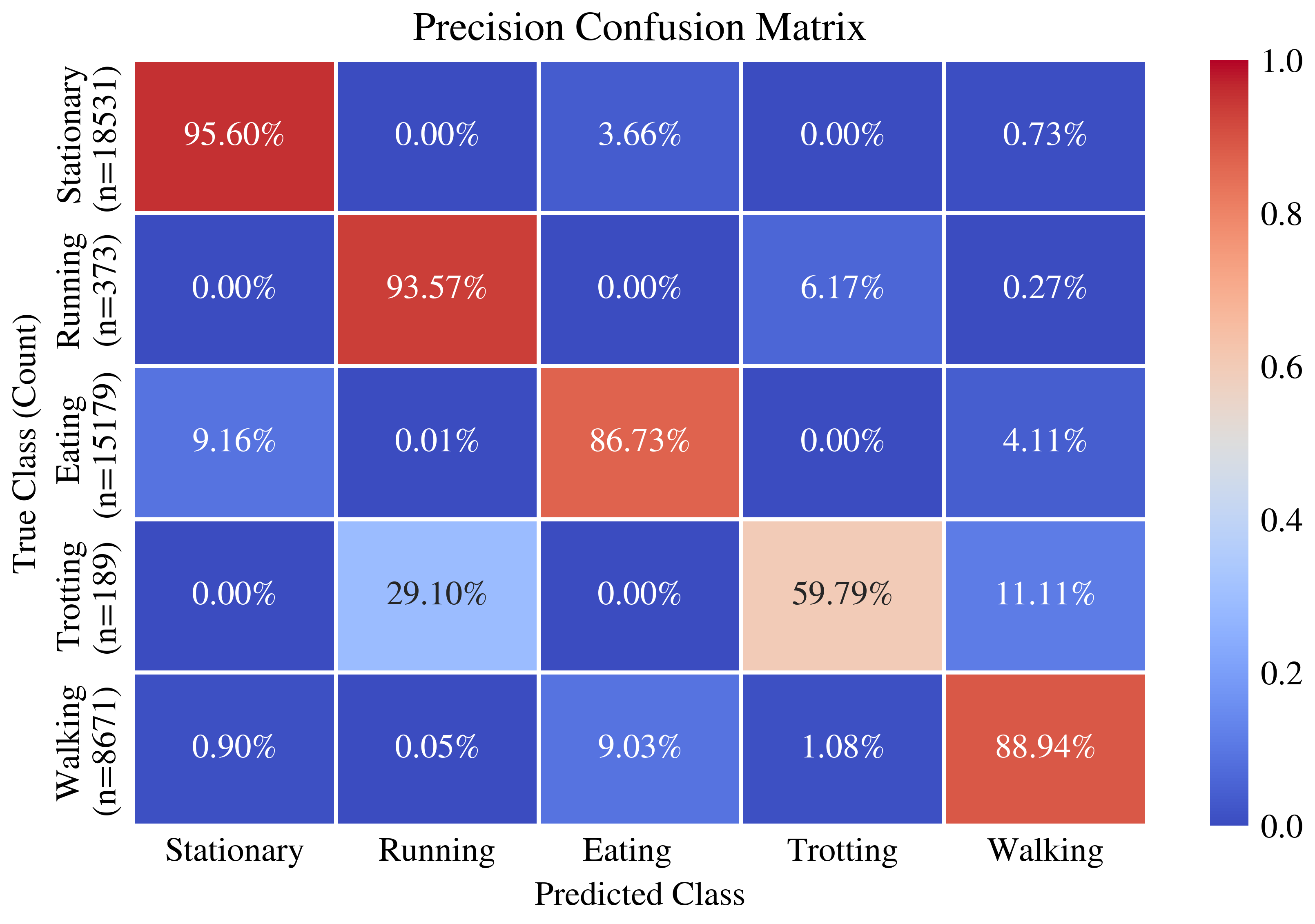}
\caption{Row-normalized confusion matrix of AAR-WaveMamba. Diagonal entries show recall for each true class.}
\label{fig:conf_matrix}
\end{figure}

The confusion matrix on the test set is presented in Figure \ref{fig:conf_matrix}. Class recall is high for \textit{Stationary} (95.60\%) and \textit{Running} (93.57\%). However, \textit{Trotting} has lower recall (59.79\%) and is frequently misclassified as \textit{Running} (29.10\%). This misclassification aligns with biomechanical reality: trotting is a transitional gait between walking and running, sharing highly overlapping acceleration amplitudes and stepping frequencies with running. This highlights a common limitation in hard-boundary classification for continuous animal locomotion.

\subsubsection{Interpretability Analysis}
To unpack the model's decision-making process, we analyzed the learned attention distributions and their direct influence on signal processing.

\begin{figure}[htbp]
\centering
\includegraphics[width=\columnwidth]{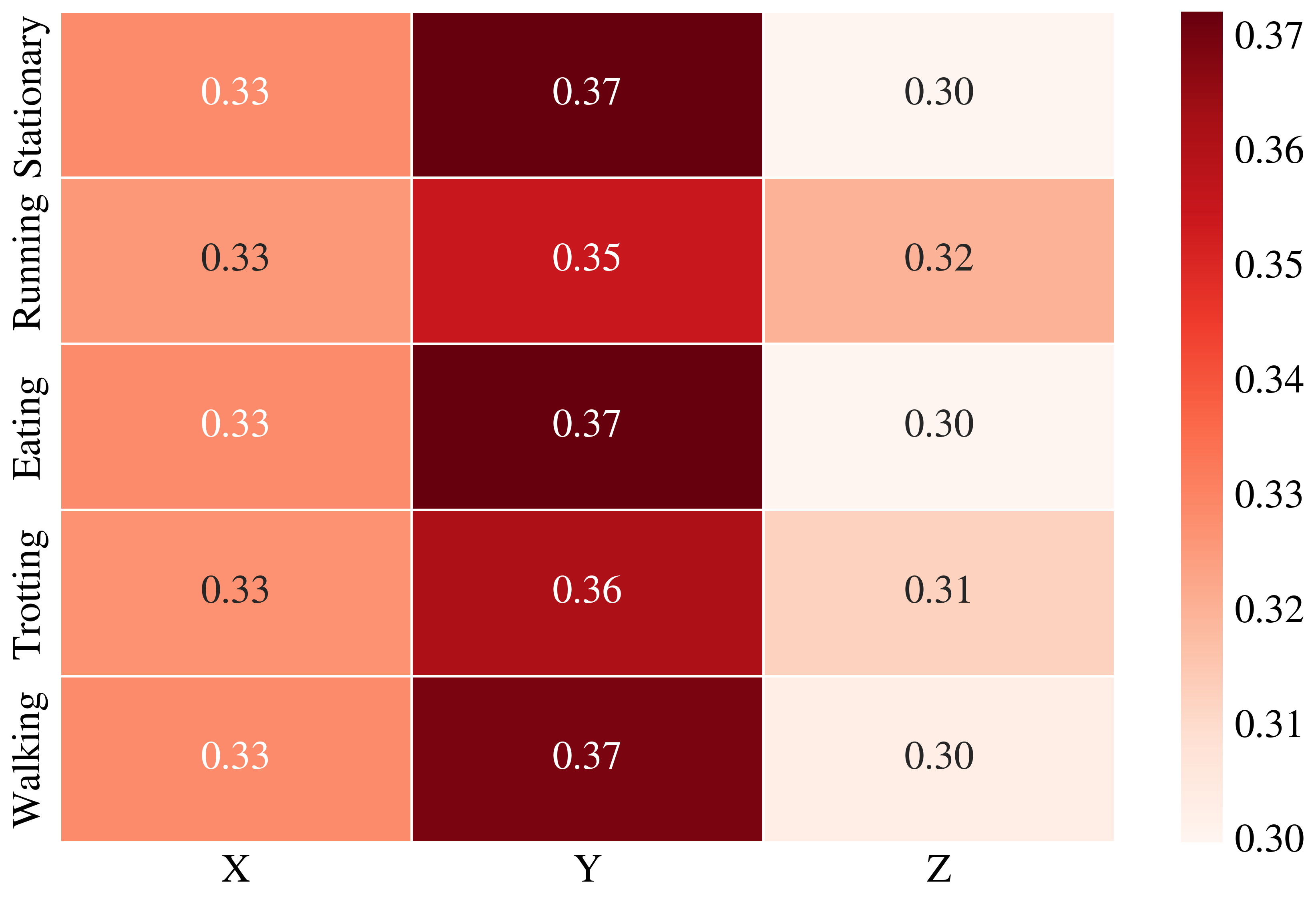}
\caption{Spatial Attention Distribution (Axis Importance) across different behaviors.}
\label{fig:dim_heatmap}
\end{figure}

\textbf{Spatial Attention Distribution:} We first examined the network's spatial prioritization. Figure \ref{fig:dim_heatmap} illustrates the normalized axis weights across behaviors. The Y-axis consistently commands the highest attention (0.35 to 0.37) across all classes, indicating it captures the primary vertical or longitudinal motion of the collar. The X-axis maintains a steady weight near 0.33, while the Z-axis registers the lowest baseline importance (0.30 to 0.32). However, the DAE module proves highly adaptive: during intense aerial kinematics like \textit{Running} and \textit{Trotting}, it reallocates energy, boosting attention on the Z-axis (up to 0.32) to capture complex, cross-axis physical synergies. By discarding the assumption of equal axis importance, the DAE prevents less informative dimensions from diluting feature extraction.

\begin{figure}[htbp]
\centering
\includegraphics[width=\textwidth]{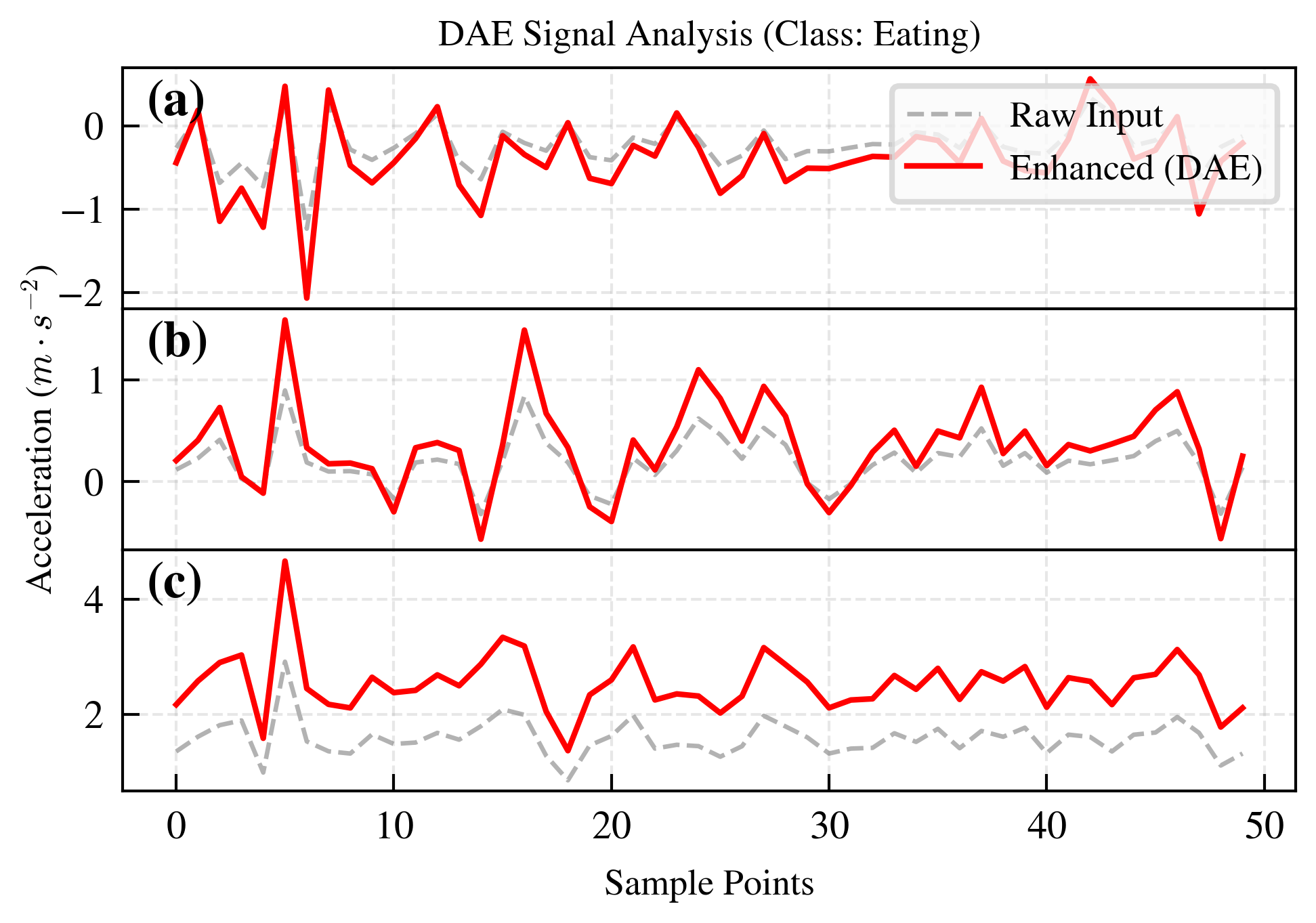}
\caption{Visualization of adaptive signal recalibration by the DAE module for an 'Eating' sample. (a) Channel X, (b) Channel Y, and (c) Channel Z.}
\label{fig:dae_signal}
\end{figure}

\textbf{Adaptive Signal Recalibration:} Guided by these spatial weights, the DAE module dynamically reconstructs the input. Figure \ref{fig:dae_signal} contrasts the raw and processed signals for an \textit{Eating} sample. Governed by the residual connection $\hat{\mathbf{X}} = \mathbf{X} \odot (1 + \mathbf{w})$, the module functions as a targeted amplifier. The Y-axis, assigned a peak weight of 0.7720, experiences a maximum effective amplification factor of 1.7720. The X and Z axes, assigned lower weights of 0.6743 and 0.5983, receive proportionally less amplification. By selectively boosting informative channels prior to the Mamba backbone, the network amplifies essential kinematic signatures while suppressing baseline sensor noise.

\begin{figure}[htbp]
\centering
\includegraphics[width=\linewidth]{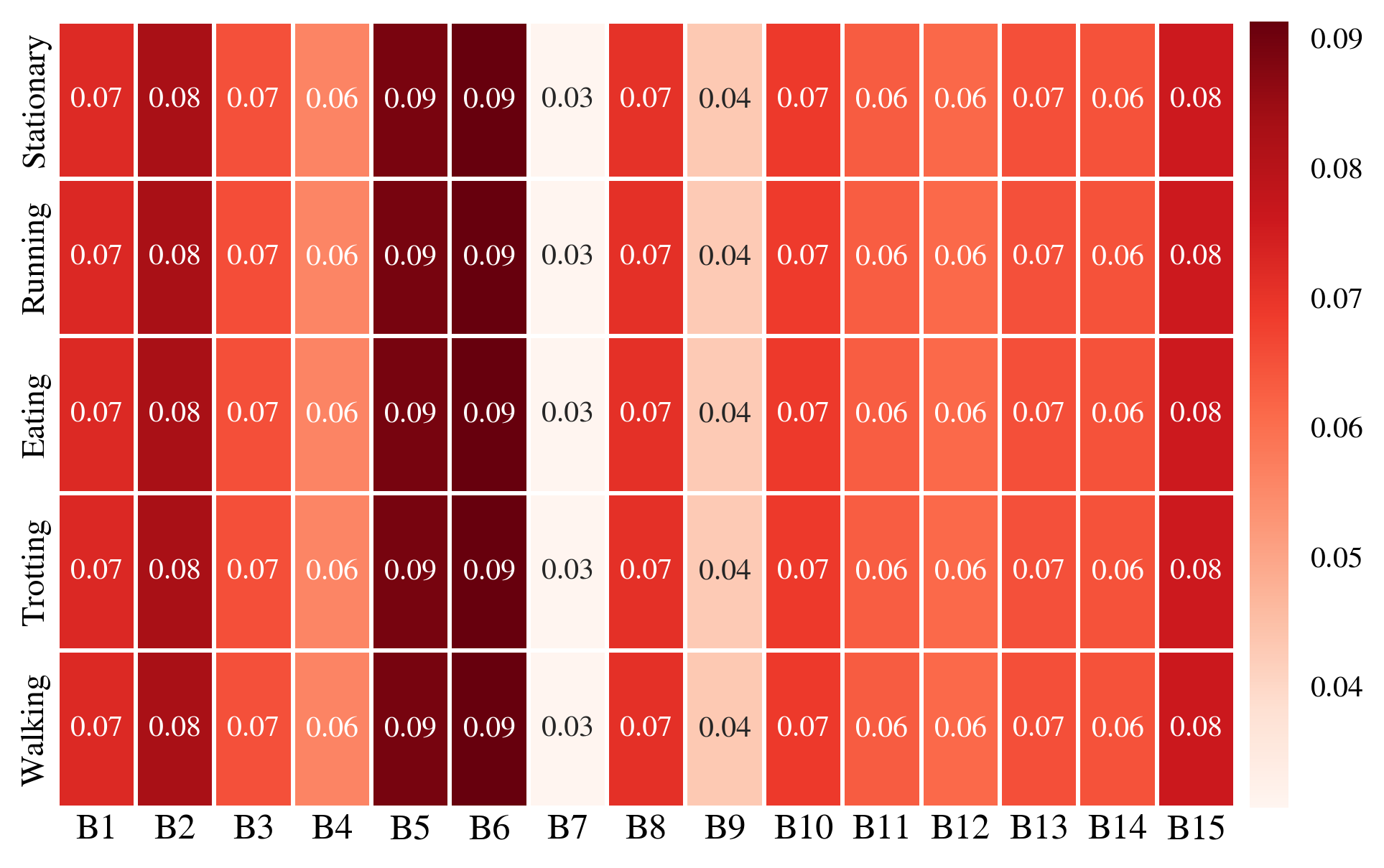}
\caption{Spectral Attention Distribution (Frequency Activation) showing the adaptive weights assigned to different wavelet sub-bands.}
\label{fig:freq_heatmap}
\end{figure}

\textbf{Spectral Attention Distribution:} Finally, Figure \ref{fig:freq_heatmap} maps the normalized attention across the 15 WPD sub-bands. The network autonomously prioritizes specific bands—most notably Bands 5 and 6 (activation scores of 0.09), alongside Bands 2 and 15 (0.08). This learned preference suggests these regions house the core physiological frequencies and impact signatures defining the subject's movement. Conversely, it actively dampens noisy or irrelevant bands, such as Band 7 (0.03) and Band 9 (0.04). Notably, this spectral filtering profile remains robust across different behaviors, confirming that the Feature Routing Block operates as a globally effective spectral filter that focuses computational resources on highly discriminative multi-scale data while mitigating environmental overfitting.

\subsection{Limitations and Future Work}
While AAR-WaveMamba demonstrates state-of-the-art performance and efficiency, several limitations remain. First, the model still struggles to perfectly distinguish between transitional dynamic behaviors (e.g., distinguishing \textit{Trotting} from \textit{Running}), primarily because these actions exist on a continuous biomechanical spectrum rather than in distinct categories. Second, our method currently relies exclusively on single-modal accelerometer data, which lacks the environmental context necessary to identify more complex social or interactive behaviors. Finally, while our subject-wise partition strategy proves the model generalizes to unseen subjects, individual physiological differences (e.g., age, weight, collar placement) still introduce domain shift challenges.

In future work, we plan to address these limitations by integrating multi-modal sensor fusion (e.g., combining accelerometer data with GPS or gyroscope signals) to provide richer spatial-temporal context.

\section{Conclusion}
\label{sec:conclusion}

In this paper, we proposed \textbf{AAR-WaveMamba}, a lightweight and robust framework for wearable sensor-based animal behavior recognition. To address the inherent challenges of directional heterogeneity and non-stationary motion signals, we introduced two novel components: a Dimension-Aware Data Enhancement (DAE) module and a Multi-scale Feature Fusion Module (MFF). The DAE module effectively recalibrates sensor axes to highlight behavior-relevant spatial dimensions, while the Fusion Module synergizes Wavelet Packet Decomposition (WPD) with the Mamba blocks to capture fine-grained time-frequency features with linear computational complexity. Extensive experiments on a real-world goat dataset demonstrated that AAR-WaveMamba achieves a superior accuracy of \textbf{90.94\%} and a macro F1-score of \textbf{83.07\%}, outperforming the baselines in Table~\ref{tab:comparison} on both metrics. Crucially, our efficiency analysis reveals that the proposed model reduces FLOPs by approximately \textbf{94\%} compared to Transformer-based approaches, while delivering a 3$\times$ increase in inference throughput. Furthermore, visualization analyses confirmed the physical interpretability of the model, showing that it correctly prioritizes key frequency bands (e.g., limb movement frequencies) and spatial axes (e.g., Y-axis for grazing) consistent with biological kinematic laws.

In future work, we plan to deploy the quantized AAR-WaveMamba model onto low-power edge devices (e.g., MCU-based collars) to achieve real-time, on-device behavior monitoring. Additionally, we aim to extend this framework to other livestock species to validate its cross-domain generalization capabilities.

\section*{Declarations}
\begin{itemize}
\item \textbf{Funding:} This work was supported by the National Natural Science Foundation of China under Grant 62406094, and the Research Startup Fund of Hangzhou Dianzi University under Grant KYS085624257.
\item \textbf{Competing Interests:} The authors declare that they have no competing interests.
\item \textbf{Ethics Approval:} Ethical review and approval were not required for this study as it utilizes a publicly available dataset.
\item \textbf{Data Availability:} The datasets analyzed during the current study are available in the public Multi Sensor-Orientation Movement Data of Goats dataset repository \cite{kamminga2018robust}.
\item \textbf{Code Availability:} The source code of the proposed AAR-WaveMamba is publicly available at \url{https://github.com/jkluiofgh/AAR-WaveMamba}.
\item \textbf{Authors' Contributions:} Dongfang Wang: Conceptualization, Methodology, Software, Writing - Original Draft. Axiu Mao: Supervision, Funding acquisition, Writing - Review \& Editing. Lei Shen: Validation, Data Curation. Wenbin Jiang: Investigation. Shaowei Jiang: Formal analysis. Kaiying Wang: Resources. All authors read and approved the final manuscript.
\end{itemize}

\bibliography{sn-bibliography}
\end{document}